\documentclass[dvipsnames]{article}
\PassOptionsToPackage{numbers,sort&compress}{natbib}
\usepackage[final]{slai}
\usepackage{natbib}
\usepackage[utf8]{inputenc}
\usepackage[T1]{fontenc}
\usepackage[english]{babel}
\usepackage{amsmath,amsfonts,amssymb}
\usepackage{mathpazo}
\usepackage[xcharter,bigdelims,vvarbb,noamssymbols,nosymbolsc]{newtxmath}
\usepackage[scaled=1.1]{zlmtt}
\usepackage{bm,microtype,ragged2e,hyphenat}
\usepackage{graphicx,float,wrapfig,fontawesome5}
\usepackage[labelfont=bf]{caption}
\usepackage{subcaption}
\usepackage{booktabs,multirow,makecell}
\usepackage{tabularx,array,longtable,colortbl}
\usepackage{nicefrac,siunitx,enumitem,listings}
\usepackage[ruled,vlined]{algorithm2e}
\usepackage{algorithmic,placeins,epigraph}
\usepackage{xcolor}
\definecolor{slai}{HTML}{B34A78}
\definecolor{academicblue}{RGB}{54,95,145}
\usepackage{tikz}
\usetikzlibrary{arrows.meta,positioning,fit,calc}
\usepackage[most,breakable]{tcolorbox}
\usepackage{mdframed,etoolbox,url}
\usepackage[colorlinks,linkcolor=RoyalBlue,anchorcolor=BrickRed,
 citecolor=RoyalBlue,urlcolor=RoyalBlue]{hyperref}
\usepackage{cleveref}
\usepackage{fancyhdr}
\crefname{equation}{Eq.}{Eqs.}
\crefname{figure}{Figure}{Figures}
\crefname{table}{Table}{Tables}
\crefname{section}{Section}{Sections}
\Crefname{section}{Section}{Sections}

\newcommand{\system}{\textsc{Visual-FD}}

\renewcommand{\sectionmark}[1]{\markright{\thesection.\ #1}}
\fancypagestyle{plain}{%
 \fancyhf{}
 \fancyhead[L]{\raisebox{0pt}[0pt][0pt]{\includegraphics[width=2.0cm,keepaspectratio]{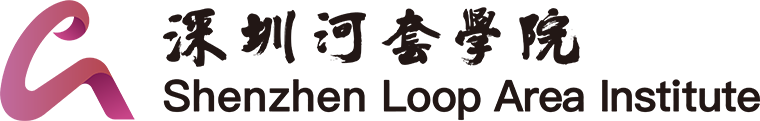}}}
 \fancyhead[R]{\small\system{}}
 \fancyfoot[C]{\thepage}
 }

\title{\vspace{-2em}\fontsize{15}{19}\selectfont
\texorpdfstring{\raisebox{-0.8pt}[10.8pt][0pt]{\includegraphics[width=12.7pt]{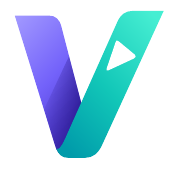}}\kern-1.1pt\textit{isualFD-27k}\kern.6pt}{VisualFD-27k}: Building 27k-Hour Audio-Visual Full-Duplex Dialogue with Streaming Causal Vision--Speech Rollout
}
\author{
Kuang~Wang\textsuperscript{1,3}\thanks{Equal contribution. $^{\ddagger}$Corresponding author.}, 
Yunxin~Li\textsuperscript{1,2$*$}, 
Zhaokai~Sun\textsuperscript{1}, 
Zhenyu~Liu\textsuperscript{1,2}, 
Yitian~Rong\textsuperscript{1}, \\
Longteng~Zhao\textsuperscript{2}, 
Taihua~Chen\textsuperscript{1}, 
Xuanyu~Zhang\textsuperscript{2}, 
Yunrong~Ma\textsuperscript{1,3}, 
Shuhan~Zhang\textsuperscript{1,3}, \\
Shuai~Wang\textsuperscript{1}, 
Zhengjun~Yue\textsuperscript{1}, 
Baotian~Hu\textsuperscript{1,2$\ddagger$}, 
Min~Zhang\textsuperscript{1,2}, 
Haizhou~Li\textsuperscript{1,3} \\[4pt]
\textsuperscript{1}Shenzhen Loop Area Institute \quad 
\textsuperscript{2}Harbin Institute of Technology, Shenzhen \\ 
\textsuperscript{3}The Chinese University of Hong Kong, Shenzhen \\[5pt]
\href{https://slai-aitp-team.github.io/VisualFD-27K/}{\textcolor{black}{\faGlobe}\,Project Page}
\quad
\href{https://huggingface.co/datasets/HIT-TMG/VisualFD-27k}{\raisebox{-1.6pt}{\includegraphics[height=10.5pt]{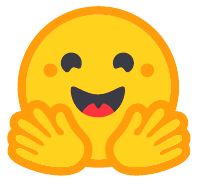}}\,Dataset}
\quad
\href{https://github.com/SLAI-AITP-Team/VisualFD-27K}{\textcolor{black}{\faGithub}\,Code}
}
\date{}

\makeatletter
\patchcmd{\@maketitle}{SLAI\textsuperscript{2} Training Platform Technical Report (Part I)}{\system{}}{}{\PackageError{visual-fd}{SLAI heading changed}{Check the title block}}
\makeatother
\begin{document}
\raggedbottom
\vspace{-2em}
\maketitle
\vspace{-1em}
\begin{abstract}
Multimodal assistants are evolving toward full-duplex, omni interaction—seeing, listening, and speaking simultaneously. Yet large-scale open datasets that capture the continuous alignment between ongoing speech and evolving visual scenes remain scarce. To bridge this gap, we introduce \textbf{\system{}}, a scalable framework for synthesizing audio-visual full-duplex dialogue from real-world videos. We curate videos suitable for sustained interaction from \textbf{1.7 million} source videos and leverage \textbf{620K user personas} to construct role-specific hierarchical visual contexts. Building on these visual contexts, {Streaming Causal Vision--Speech Rollout} simulates a user and an AI assistant conversing over a shared video. It plans and synthesizes one utterance at a time, using the resulting speech timing to align speech with visual events and replan unspoken content as new evidence emerges.
The \mbox{resulting} \textbf{\mbox{VisualFD-27k}} comprises 27.3K hours of full-duplex interaction across nearly 600K dialogues grounded in 300K real-world videos, with balanced coverage of Chinese and English. Beyond scale, \mbox{VisualFD-27k} captures how visual events reshape ongoing dialogue through interruptions and mid-utterance self-revisions. These behaviors occur in 80.8\% of dialogues, with 95.5\% of interruptions visually grounded.
To evaluate this capability, we introduce \textbf{VisualFD-Bench}, a benchmark for visually grounded full-duplex interaction, and fine-tune MiniCPM-o 4.5 on \mbox{VisualFD-27k}. On our benchmark, the fine-tuned model better tracks evolving user intent (70\% to 81\%), alongside improved real-time self-revision capabilities, with gains in both success rate (8.16\% to 15.31\%) and revision quality (1.94 to 2.21). Beyond our benchmark, the model demonstrates strong cross-task generalization, improving accuracy across all four streaming video benchmarks (gains of 16.89\% on OVO-Bench) and raising the overall score for speech-only full-duplex interaction on HumDial-FDBench by an average of 11.00 points across both languages.
\end{abstract}

\suppressfloats[t] 
\section{Introduction}
\label{sec:intro}

\begin{figure*}[t]
\centering
\includegraphics[width=\textwidth]{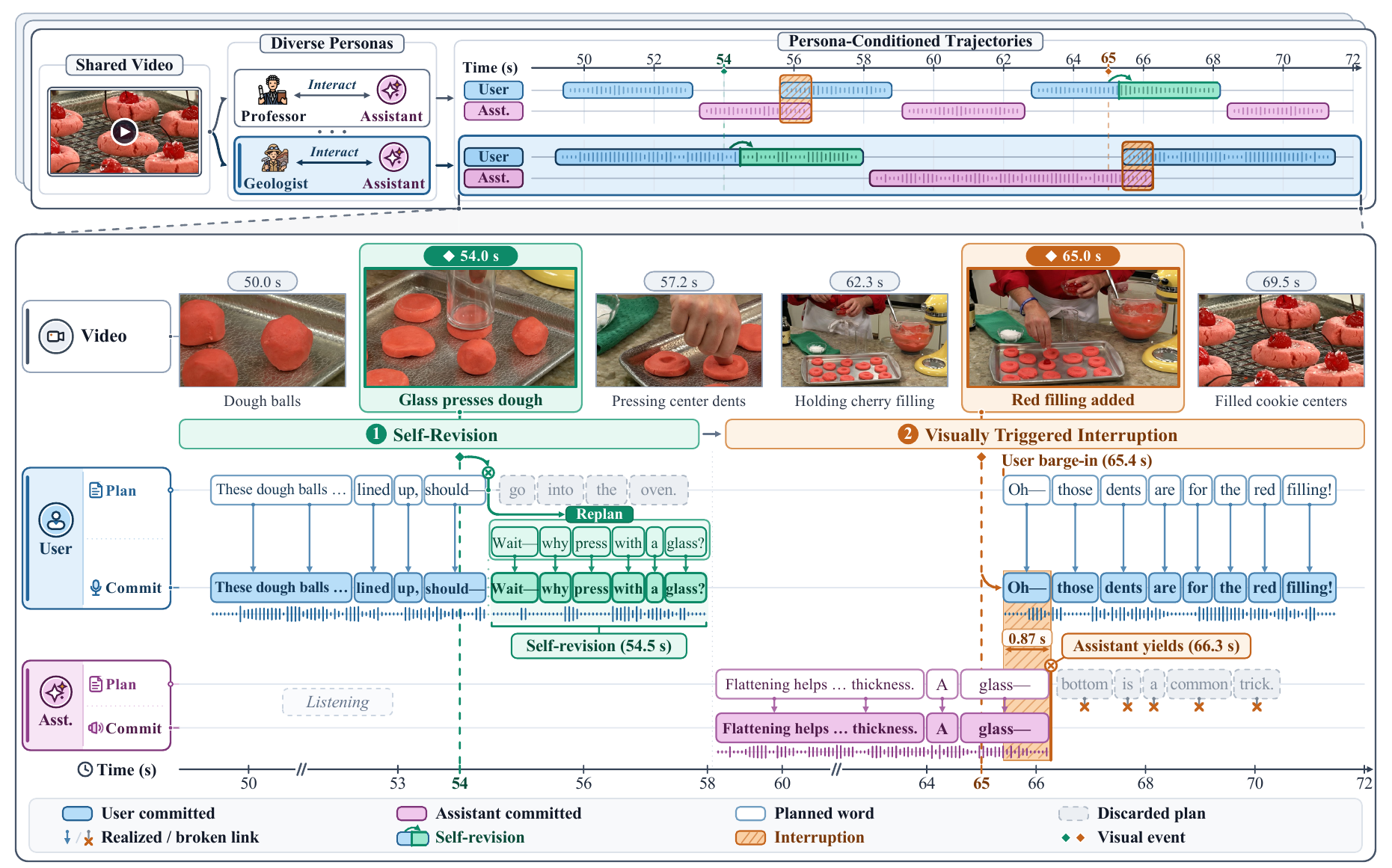}
\caption{\textbf{Visually grounded full-duplex dialogue across user personas.} The two personas follow different dialogue trajectories (top). In the highlighted dialogue (bottom), the user revises a question after seeing a glass press the dough, then interrupts the assistant when red filling appears, preserving spoken prefixes while discarding dashed unspoken plans.}
\label{fig:teaser}
\label{fig:cookie}
\end{figure*}

Multimodal assistants are evolving from turn-based question answering toward full-duplex omni interaction, where they can see, listen, and speak simultaneously. In such interactions, visual events can change the course of a conversation even while a participant is speaking (\cref{fig:teaser}). Users may revise their questions mid-utterance or interrupt an ongoing response, while assistants may spontaneously revise their answers in light of new visual evidence. Such capabilities are emerging in both proprietary systems (e.g., Gemini 3.8 Live~\cite{google2026gemini38live}, ChatGPT Voice~\cite{openai2026chatgptvoice}, and, more recently, Skydive~\cite{openai2026skydive}, which can even operate a computer) and open models (e.g., MiniCPM-o 4.5~\cite{cui2026minicpmo45} and DuplexOmni~\cite{huang2026duplexomni}). Benchmarks such as OmniInteract~\cite{lu2026omniinteract} and DIVE~\cite{chen2026dive} likewise extend evaluation beyond visual understanding to real-time conversational adaptation. Supporting such interactions requires training data that continuously align evolving visual scenes with ongoing speech, enabling models to learn when to speak and what to say based on the visual and speech information available at each moment. Yet large-scale public corpora of this kind remain scarce (\cref{tab:comparison}).

Given the high cost of collecting such data at scale across diverse real-world scenes, synthesizing full-duplex dialogue over existing videos offers a promising alternative. DuplexOmni~\cite{huang2026duplexomni} extends the script-then-render paradigm of speech-only dialogue synthesis to video-grounded interactions, planning dialogue content and interaction timing before synthesizing speech. However, an independently evolving visual stream exposes an \textbf{intrinsic temporal coupling between speech timing and interaction decisions}. Speech duration determines which visual events occur during an utterance. In turn, these events can prompt participants to interrupt or revise, altering the content and timing of subsequent speech. In \cref{fig:teaser}, for example, the user revises their question upon seeing a glass press the dough. As the assistant answers the revised question, the appearance of red filling prompts the user to interrupt. Such dependencies are difficult to anticipate before speech synthesis, calling for interaction decisions to be revisited as speech and visual events unfold.

To address this challenge at scale, we propose \textbf{\system{}}, a three-stage framework for synthesizing visually grounded full-duplex spoken dialogues from real-world videos (\cref{fig:architecture}). \textbf{(1)~Interaction-Oriented Video Curation.} We apply rule-based, signal-aware, and semantic-aware filters in sequence to 1.7 million source videos from nine public datasets, selecting visually driven videos with appropriate pacing for sustained dialogue. \textbf{(2)~Role-Specific Hierarchical Visual Contexts.} We organize visual information into fine-grained observations of recent changes and compact summaries of earlier events, exposing each observation only when its supporting evidence becomes available. Drawing on 620K user profiles sampled from PersonaHub~\cite{ge2024personahub}, we tailor visual descriptions to each user persona's knowledge and interests to reflect differences in what users notice and recognize. Keyframes capturing salient visual changes serve as visual event anchors for reassessing the ongoing interaction. \textbf{(3)~Streaming Causal Vision--Speech Rollout.} Building on these visual contexts, we simulate a user and an AI assistant conversing over a shared video. We incrementally plan and synthesize one candidate utterance at a time. Its duration determines which visual events occur during speech, while word-level timestamps establish what the listener has heard at each event. Based on this evidence, the speaker reassesses whether to continue or revise the utterance, while the user may also interrupt an ongoing assistant response. We preserve the spoken prefix and replan the rest as needed, maintaining continuous vision--speech alignment.

Using \system{}, we generate Chinese and English dialogues under distinct user personas for 300K real-world videos spanning 19 visual topics, yielding \textbf{VisualFD-27k}, a balanced Chinese--English corpus comprising 27.3K hours of full-duplex interaction across nearly 600K dialogues.
A distinctive feature of VisualFD-27k is the \textbf{continuous alignment between the visual stream and ongoing spoken dialogue}, which allows both participants to adapt their conversational behavior as the scene evolves.
This is reflected in interruptions and mid-utterance self-revisions, which collectively occur in 80.8\% of dialogues.
User interruptions involve visual cues alone (53.7\%), spoken content alone (4.5\%), or both (41.8\%) (\cref{sec:corpus_dynamics}).
In the latter case, users interrupt only after observing the relevant visual event and hearing the corresponding words from the assistant.
Mid-utterance self-revisions enable real-time refinement of speech in response to new visual evidence.

We evaluate VisualFD-27k in terms of both data quality and downstream utility.
For data quality, automatic evaluation of 1,000 sampled dialogues reveals strong cross-turn coherence (4.80/5), substantial visual information gain (80.06\%), and high visual factuality at reply onset (89.04\%), consistent with human judgments (\cref{sec:corpus_quality}).
For downstream utility, we introduce \textbf{VisualFD-Bench}, a bilingual benchmark for visually grounded full-duplex interaction comprising 300 evaluation samples across three tasks: user interruptions, user self-revisions, and assistant self-revisions.
Fine-tuning MiniCPM-o 4.5~\cite{cui2026minicpmo45} on VisualFD-27k improves performance across all three tasks on our development set, raising interruption success from 29.1\% to 50.9\%, user intent coverage from 70\% to 81\%, and self-revision success from 8.2\% to 15.3\%.
We further evaluate cross-task generalization across video understanding and interaction, spoken instruction following, and speech-only full-duplex interaction (\cref{sec:exp_dynamics}). The model improves accuracy on all six video understanding benchmarks (up to 16.89 percentage points on OVO-Bench~\cite{li2025ovobench}) and raises the overall score on HumDial-FDBench~\cite{wang2026humdial} by an average of 11.00 points across both languages.

\begin{samepage}
Our main contributions are threefold:
\begin{itemize}[leftmargin=*, itemsep=2pt, topsep=2pt]
    \item \textbf{\system{}: A scalable framework for visually grounded full-duplex dialogue synthesis.}
    We address the temporal coupling between speech timing and interaction decisions through Streaming Causal \mbox{Vision--Speech} Rollout. As visual events unfold, speakers can revise their utterances and users can interrupt the assistant based on what they have seen and heard so far.

    \item \textbf{VisualFD-27k: A large-scale bilingual corpus with continuous vision--speech alignment.}
    We provide 27.3K hours of Chinese and English dialogue with separate user and assistant speech tracks aligned to the video timeline. These tracks preserve overlapping speech during user interruptions and mid-utterance self-revisions by both participants.

    \item \textbf{VisualFD-Bench: A bilingual benchmark for real-time full-duplex interaction.}
    We assess both response timing and quality as models handle user interruptions, track evolving user intent, and spontaneously revise their responses in light of new visual evidence.
\end{itemize}
\end{samepage}

\section{Related Work}
\label{sec:related_work}

\paragraph{Streaming Multimodal Interaction.}
A question about a video may arrive before the answer comes into view.
In MMDuet~\cite{wang2024mmduet}, users can ask questions during playback, and the model decides after each frame whether to reply in text.
LiveCC~\cite{chen2025livecc} learns live commentary by interleaving video frames with timestamped speech transcripts.
A spoken reply can outlast the scene that prompted it.
MiniCPM-o~4.5~\cite{cui2026minicpmo45} aligns video, audio input, and speech output on a shared timeline so it can watch and listen as it speaks.
OmniInteract~\cite{lu2026omniinteract} evaluates response timing and interruption handling, and DIVE~\cite{chen2026dive} tests whether a model can track repeated actions and adapt an ongoing reply to a user's correction.
We build training data for these decisions in ongoing video conversations.

\paragraph{Visually Grounded Dialogue Data.}
Multimodal Interaction~\cite{agrawal2025seamless,li_unimoe,li2025uni2omni} captures speech and gestures in synchronized recordings of face-to-face conversations.
For spoken guidance in first-person videos, EgoVoice~\cite{kim2026egovoice} resynthesizes user and instructor speech from edited HoloAssist~\cite{wang2023holoassist} transcripts, fitting each utterance into its original time interval.
Researchers can also generate dialogue from descriptions of existing images and videos.
LLaVA-Video-178K~\cite{zhang2024llavavideo} pairs videos with detailed captions and generated questions and answers.
ProAssist~\cite{zhang2025proassist} turns timestamped descriptions of first-person videos into text dialogues that guide a user through a task.
It varies how often users speak, so the assistant sometimes offers advice unprompted and sometimes answers questions.
For spoken dialogue about a still image, MoshiVis~\cite{royer2026moshivis} gives two language models the same caption.
They take turns as user and assistant before both voices are synthesized.
OmniVChat~\cite{he2026omnivchat} generates and verifies user videos with synchronized audio and provides reference replies in text.
In \mbox{\system{}}, both participants share a real-world video.
We generate their conversation from the unfolding events and align separate user and assistant speech tracks to the video.

\paragraph{Full-Duplex Dialogue Synthesis.}
Synthesis methods differ in how they determine the timing and content of interruptions.
DuplexDrama~\cite{duplexdrama2026} scripts interruptions and backchannels, then uses word timestamps from the synthesized speech to assemble overlapping speech tracks.
\mbox{DuplexGen}~\cite{kim2026duplexgen} makes turn-taking decisions during text generation.
Given a partial user utterance, a model calibrated to human judgments for each scenario decides whether the assistant should keep listening, backchannel, or take the floor.
Other methods derive timing from speech itself.
In Agentic-DuplexGen~\cite{wang2026agenticduplexgen}, two full-duplex models follow a script but decide when to speak by listening to each other.
The user simulator SpokenUS~\cite{lee2026spokenus} monitors the assistant's speech to decide when to interrupt.
DuplexOmni~\cite{huang2026duplexomni} uses video event annotations to generate full-duplex dialogues.
Its Writer drafts the dialogue and its Director marks interruption onsets and speech cutoffs before speech synthesis.
In \system{}, Streaming Causal Vision--Speech Rollout synthesizes each candidate utterance before scheduling an interruption or self-revision. Word timestamps tell us how much of the utterance the user has heard when a visual event occurs. The user can then respond to the event, the spoken words, or both.

\section{\system{}: Streaming Causal Vision--Speech Rollout}
\label{sec:method}

\begin{figure*}[tbp]
\centering
\includegraphics[width=\linewidth]{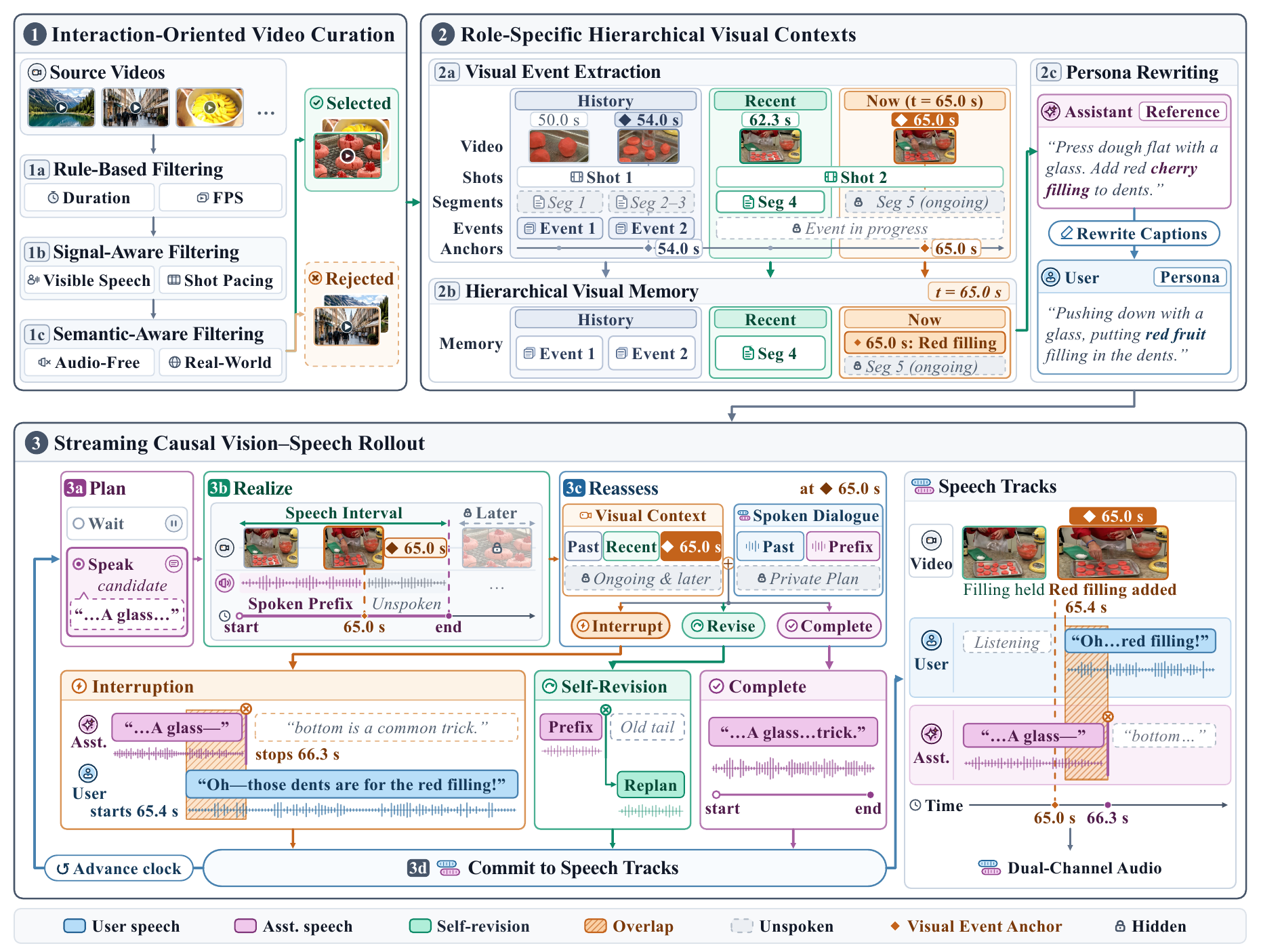}
\caption{\textbf{Overview of the \system{} framework.} (1) Interaction-Oriented Video Curation selects videos for sustained dialogue. (2) Role-Specific Hierarchical Visual Contexts combine fine-grained observations with event summaries. The user sees captions rewritten to reflect their persona, while the assistant receives the reference captions. (3) Streaming Causal Vision--Speech Rollout cycles through \emph{Plan}, \emph{Realize}, \emph{Reassess}, and \emph{Commit}. At the visual event anchor (65.0\,s), the user observes the red filling and has heard only the assistant's spoken prefix. The user interrupts at 65.4\,s, and the assistant stops at 66.3\,s.}
\label{fig:architecture}
\end{figure*}

\system{} synthesizes visually grounded full-duplex spoken dialogues from prerecorded real-world videos in three stages (\cref{fig:architecture}). We first curate visually driven videos with appropriate pacing for sustained dialogue (\cref{sec:curation}). We then construct role-specific hierarchical visual contexts that reflect what each participant can perceive and recognize at each moment (\cref{sec:memory}). Finally, Streaming Causal Vision--Speech Rollout uses the timing of synthesized speech to determine what each participant has seen and heard when making interaction decisions (\cref{sec:simulation}). The result is a pair of speech tracks aligned with the shared video timeline.

\paragraph{Task Formulation and Interaction State.}
Given a prerecorded video $V$, a user persona $z^u$, and an assistant role $z^a$, our goal is to generate two speech tracks, one for each participant, aligned with the video timeline. The video progresses independently of the conversation. For each utterance, we call the participant producing it the \emph{speaker} and the other participant the \emph{listener}. During overlapping speech, each participant is the speaker of one utterance and the listener of the other.

Although the synthesis framework has access to the entire video and candidate utterances, each participant makes interaction decisions based only on the information available at the current time. We therefore represent the state of participant $r \in \{u,a\}$ at time $t$ as
\begin{equation}
S_t^r = (C_t^r, H_t, z^r, P_t^r),
\label{eq:interaction_state}
\end{equation}
where $C_t^r$ is the role-specific visual context, $H_t$ is the shared speech history up to time $t$, $z^r$ specifies the participant's persona or role, and $P_t^r$ is their private speech plan. Each participant can revise their own unspoken continuation but has no access to the other's private speech plan. Speech already delivered remains fixed.

\subsection{Interaction-Oriented Video Curation}
\label{sec:curation}

Sustained spoken interaction requires visual events that participants can follow without the original soundtrack and a pace that leaves time for conversation. We progressively filter videos for visual quality, temporal pacing, and semantic suitability. \textbf{(1a)~Rule-Based Filtering.} To ensure sufficient visual quality and duration for multi-turn dialogue, we target durations of 30--300\,s and require frame rates above 1\,fps and resolutions above 360p. \textbf{(1b)~Signal-Aware Filtering.} We use shot duration and visible speech activity to identify visually driven scenes with a pace suitable for conversation. We retain videos with a mean shot duration of 3--60\,s, measured by TransNetV2~\cite{soucek2020transnetv2}, and visible speech activity covering at most 80\% of the video, measured by TalkNet~\cite{tao2021someone}. \textbf{(1c)~Semantic-Aware Filtering.} Since these signals alone cannot establish whether a scene is understandable without audio, we use Qwen3.5-397B-A17B~\cite{qwen2026qwen35} to assess whether viewers can follow the visual events independently of the soundtrack. We also exclude animations, virtual scenes, and videos dominated by visual effects or heavy editing.

\subsection{Role-Specific Hierarchical Visual Contexts}
\label{sec:memory}

The visual context $C_t^r$ in \cref{eq:interaction_state} depends on both when visual information becomes available and what each participant can recognize. We construct this context from time-aligned visual events, preserving recent details and longer-term context while accounting for differences in participants' knowledge and interests.

\paragraph{(2a)~Visual Event Extraction.}
To capture both fine-grained visual changes and semantically coherent events, we combine temporal segmentation with semantic aggregation. We first detect shot boundaries using TransNetV2~\cite{soucek2020transnetv2} and further divide long shots into fine-grained segments using event boundaries~\cite{shou2021gebd} detected by DiffGEBD~\cite{hwang2025diffgebd}. We then use Qwen3.5-27B~\cite{qwen2026qwen35} to describe each segment and merge semantically related adjacent segments into visual events. Within each event, we select keyframes that capture salient visual changes. These keyframes serve as \emph{visual event anchors}, marking opportunities to reassess the ongoing interaction (\cref{sec:simulation}).

\paragraph{(2b)~Hierarchical Visual Memory.}
Responding to recent changes requires fine-grained visual details, while maintaining dialogue coherence across turns requires a broader record of earlier events. We therefore organize each participant's visual context into two levels of memory (cf. VideoStreaming~\cite{qian2024streaming}):
\begin{equation}
C_t^r = (O_t^r, M_t^r),
\label{eq:visual_context}
\end{equation}
where $O_t^r$ contains \emph{fine-grained observations} of recent segments and keyframes, and $M_t^r$ stores \emph{event summaries} that condense earlier events.

Although we extract descriptions from the full video offline, we expose a description $x$ to a participant only when $\operatorname{end}(x) \leq t$, where $\operatorname{end}(x)$ denotes the last timestamp of its supporting visual evidence. This prevents descriptions from revealing events that have yet to occur. For example, at 65.0\,s in \cref{fig:architecture}, the keyframe already reveals the red filling, while the description of the ongoing segment remains unavailable until the segment ends.

\paragraph{(2c)~Persona-Conditioned Caption Rewriting.}
Participants watching the same video may differ in what they notice and recognize. Providing both with identical, detailed descriptions could reveal answers to questions the user would otherwise ask. We therefore provide the assistant with the reference captions and use DeepSeek-V4-Flash~\cite{deepseek2026v4} to rewrite them according to the user's persona $z^u$~\cite{tamoyan2025roleplay,wang2025usp}. The rewriting preserves visual facts while adapting the focus and level of detail to the user's interests and expertise.

In the same example, the assistant recognizes the filling as \emph{cherry filling}, while the user may only identify it as \emph{red fruit}, depending on their prior knowledge.

\subsection{Streaming Causal Vision--Speech Rollout}
\label{sec:simulation}

Given the visual context $C_t^r$ (\cref{sec:memory}), we construct the shared speech history $H_t$ by synthesizing and temporally aligning each candidate utterance. This allows participants to reassess the ongoing interaction based on what they have seen and heard at each eligible visual event anchor. Each iteration proceeds in four steps (\Cref{alg:rollout}).

\textbf{(3a)~Plan.} At time $s_r$, participant $r$ decides whether to speak or remain silent based on the current interaction state $S_{s_r}^r$. If they choose to speak, we use DeepSeek-V4-Flash~\cite{deepseek2026v4} to generate a candidate utterance reflecting their communicative intent and the available visual and conversational context.

\textbf{(3b)~Realize.} To establish when spoken content becomes available to the listener, we synthesize the candidate utterance using VoxCPM~\cite{zhou2025voxcpm} for the user and the Serena voice of Qwen3-TTS~\cite{hu2026qwen3tts} for the assistant. We then obtain word-level timestamps using Qwen3-ForcedAligner~\cite{shi2026qwen3asr}. Let $s_r$ and $e_r$ denote the onset and end of the synthesized utterance. At any time $t \in [s_r,e_r]$, the \emph{spoken prefix} $U_r(t)$ comprises the audio delivered so far and the words completed by $t$.

\textbf{(3c)~Reassess.} As new visual evidence emerges during speech, participants may reconsider their interaction decisions. At each eligible visual event anchor $\tau \in [s_r,e_r]$, we update the shared speech history by combining the spoken prefix with previously delivered speech:
\begin{equation}
H_\tau = \operatorname{Merge}\bigl(H_\tau^{\mathrm{prev}},\, U_r(\tau)\bigr).
\label{eq:observation}
\end{equation}
Here, $H_\tau^{\mathrm{prev}}$ contains speech from other utterances delivered by $\tau$, and the merge preserves their temporal alignment and overlaps. Based on the updated interaction state, the speaker reassesses whether to continue or revise the ongoing utterance~\cite{levelt1983monitoring}, and the user may also consider interrupting if the assistant is speaking. Only the speaker has access to their private speech plan $P_\tau^r$.

\textbf{(3d)~Commit.} To preserve the causal progression of dialogue, we keep speech already delivered unchanged while allowing the unspoken continuation to be replanned. Given the actual stopping time $c_r$, we commit the corresponding spoken prefix to the speaker's track~\cite{schlangen2009incremental}:
\begin{equation}
U_r^{\mathrm{commit}} = U_r(c_r),
\qquad s_r \leq c_r \leq e_r.
\label{eq:commit_replan}
\end{equation}
The entire utterance is retained if it proceeds as planned ($c_r=e_r$). Otherwise, only the delivered portion is preserved, and subsequent interaction is replanned from the updated state. At any later decision time $t$, the speech history includes this utterance only through $\min(t,c_r)$.

\paragraph{Interaction Scheduling.}
To simulate diverse and natural interaction patterns, we use visual event anchors to schedule opportunities for interaction. An anchor does not require either participant to speak. Participants may remain silent when visual changes provide little new information. Either participant may make a mid-utterance self-revision as new evidence emerges. Only the user may interrupt the assistant, resulting in overlapping speech (\cref{fig:architecture}). The offline policy controls the distribution of interaction behaviors, while participants formulate their responses using only the information available at the time of each decision.

\section{The VisualFD-27k Corpus}
\label{sec:dataset}

We conduct Chinese and English duplex rollouts with distinct user personas to simulate diverse interaction trajectories over the same video. Each dialogue includes separate user and assistant speech tracks and time-aligned transcripts. We examine the corpus composition and coverage (\cref{sec:corpus_stats}), visually grounded interaction dynamics (\cref{sec:corpus_dynamics}), and data quality (\cref{sec:corpus_quality}).

\subsection{Corpus Composition and Coverage}
\label{sec:corpus_stats}

\begingroup
\setlength{\intextsep}{0pt}
\definecolor{tblHi}{HTML}{EAEAEA}%
\setlength{\aboverulesep}{0pt}%
\setlength{\belowrulesep}{0pt}%
\setlength{\extrarowheight}{0.2pt}%
\newcommand{\ov}[1]{\cellcolor{tblHi}\textbf{#1}}
\newcommand{\cat}[1]{\textbf{#1}}
\begin{table}[H]
\centering\fontsize{8.3}{9.3}\selectfont
\captionsetup{skip=4pt,font=small}
\caption{\textbf{Overall statistics of VisualFD-27k.} Dialogue duration includes pauses and counts overlap once. Active speech sums both tracks. Multi-turn dialogues require at least two assistant replies.}
\label{tab:corpus_stats}
\setlength{\tabcolsep}{7pt}
\renewcommand{\arraystretch}{0.98}
\begin{tabularx}{\linewidth}{lXrrr}
\toprule
\textbf{Level} & \textbf{Statistic} & \textbf{English} & \textbf{Chinese} & \textbf{Overall} \\
\midrule
 & Unique videos & 299,002 & 298,703 & \ov{300,908} \\
 & Dialogues & 299,002 & 298,703 & \ov{597,705} \\
 & Total dialogue duration (h) & 13,735.25 & 13,582.91 & \ov{27,318.16} \\
\multirow{-4}{*}{\cat{Corpus}} & Active speech time (h) & 12,601.31 & 12,255.21 & \ov{24,856.52} \\
\midrule
 & Mean dialogue duration (s) & 165.37 & 163.70 & \ov{164.54} \\
 & Mean utterances per dialogue & 12.43 & 11.82 & \ov{12.13} \\
\multirow{-3}{*}{\cat{Text}} & Multi-turn dialogues (\%) & 98.44 & 97.75 & \ov{98.10} \\
\midrule
 & User utterances & 1,858,051 & 1,765,711 & \ov{3,623,762} \\
 & Assistant utterances & 1,858,037 & 1,765,581 & \ov{3,623,618} \\
 & Mean user utterance duration (s) & 8.00 & 8.99 & \ov{8.49} \\
\multirow{-4}{*}{\cat{Utterance}} & Mean assistant utterance duration (s) & 16.41 & 15.99 & \ov{16.21} \\
\bottomrule
\end{tabularx}
\end{table}
\endgroup

\begingroup
\setlength{\intextsep}{6pt}
\begin{figure}[H]
\centering
\includegraphics[width=0.90\linewidth]{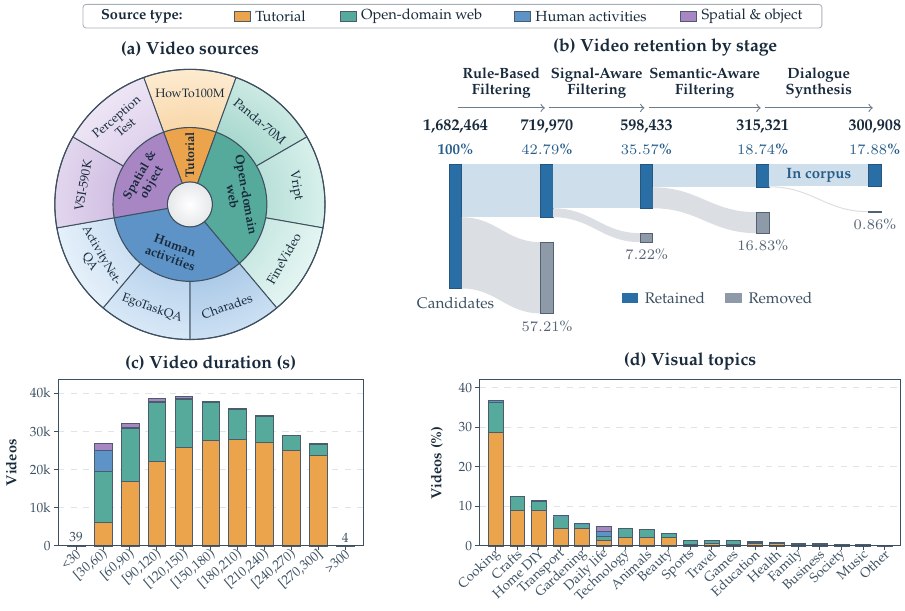}
\captionsetup{skip=2pt,font=small}
\caption{\textbf{Video selection and diversity in VisualFD-27k.} (a)~Equal sectors represent individual sources. (b)~Retention at each stage is relative to all candidates. Step~3 combines active-speaker and semantic filtering. (c--d)~Video duration and topic distributions by source type.}
\label{fig:source_topic_distributions}
\end{figure}
\endgroup

\begingroup
\vspace{-5pt}
\linespread{0.95}\selectfont
\paragraph{Video selection and coverage.}
We draw 1,682,464 candidate videos from nine public datasets spanning tutorials, open-domain web videos, human activities, and spatial and object perception (\cref{fig:source_topic_distributions}(a)).
Interaction-oriented filtering (\cref{sec:curation}) retains 315,321 videos, of which 300,908 yield full-duplex dialogues (\cref{fig:source_topic_distributions}(b)).
Of these videos, 32.50\% last under two minutes and 18.55\% last at least four minutes (\cref{fig:source_topic_distributions}(c)).
The videos cover 19 visual topics (\cref{fig:source_topic_distributions}(d)).
While cooking, crafts, and home improvement account for 60.94\% of the videos, the corpus also encompasses everyday activities, sports, travel, and other real-world scenarios.\par
\endgroup

\begingroup
\vspace{-5pt}
\linespread{0.95}\selectfont
\paragraph{Corpus statistics.}
VisualFD-27k comprises 597,705 dialogues spanning 27.32K hours across 300,908 real-world videos (\cref{tab:corpus_stats}).
\textbf{(1)~Balanced bilingual coverage.} Chinese and English account for 49.72\% and 50.28\% of the total interaction time, respectively, with 98.63\% of videos paired with dialogues in both languages.
\textbf{(2)~Sustained multi-turn interaction.} Dialogues average 164.54 seconds and 12.13 utterances, with 98.10\% spanning multiple turns, providing extended contexts for modeling how conversations evolve alongside visual events.\par
\endgroup

\paragraph{User personas.}
Differences in knowledge, goals, and personality can shape how viewers interpret visual events and engage in conversation. To capture such individual differences, we randomly sample 620K profiles from PersonaHub~\cite{ge2024personahub} and adapt them to individual videos (\cref{fig:persona_coverage}). The resulting personas span diverse occupational and knowledge backgrounds, with research forming the largest group (43.11\%). Viewing motivations cover both goal-directed activities, such as practical application (27.40\%) and learning (24.00\%), and more exploratory or recreational interests. We further characterize individual differences along the Big Five personality dimensions. The personas span all three rating levels across all five traits, with high ratings most prevalent for conscientiousness (52.60\%), openness (33.90\%), and agreeableness (33.40\%).

\begingroup
\setlength{\intextsep}{4pt}
\begin{figure}[H]
\centering
\includegraphics[width=\linewidth]{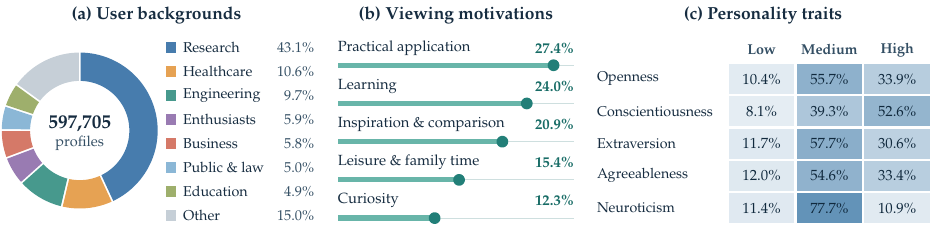}
\captionsetup{skip=3pt,font=small}
\caption{\textbf{Diversity of user personas in VisualFD-27k.} (a)~User backgrounds, (b)~viewing goals, and (c)~Big~Five personality traits. Panels (a) and (c) cover the full corpus. Panel (b) uses a stratified sample (\Cref{sec:source_coverage}).}
\label{fig:persona_coverage}
\end{figure}
\endgroup

\begingroup
\setlength{\intextsep}{3pt}
\definecolor{tblOurs}{HTML}{EAEAEA}%
\definecolor{tblBand}{HTML}{F5F5F5}%
\newcommand{\corpusGroup}[1]{\rowcolor{tblBand}\multicolumn{9}{l}{\textbf{#1}}}
\setlength{\aboverulesep}{0pt}%
\setlength{\belowrulesep}{0pt}%
\setlength{\extrarowheight}{0.2pt}%
\begin{table}[H]
\hypersetup{citecolor=black}
\centering
\captionsetup{skip=4pt,font=small}
\caption{\textbf{Comparison of VisualFD-27k with existing corpora.} Hours measure video (V), interaction (I), or audio (A). T and S denote text and speech. Personalization requires profiles or styles beyond task roles.}
\label{tab:comparison}
\setlength{\tabcolsep}{1.55pt}
\renewcommand{\arraystretch}{1.02}
\fontsize{7.7}{8.9}\selectfont
\newcommand{\corpusyes}{\ensuremath{\checkmark}}
\newcommand{\corpusno}{\ensuremath{\times}}
\newcommand{\modtt}{T$\to$T}
\newcommand{\modss}{S$\leftrightarrow$S}
\begin{tabularx}{\linewidth}{Xlrclcccc}
\toprule
 & \multicolumn{2}{c}{\textbf{Scale}} & & \multicolumn{2}{c}{\textbf{Visual Context}} &
\multicolumn{3}{c}{\textbf{Interaction}} \\
\cmidrule(lr){2-3}\cmidrule(lr){5-6}\cmidrule(lr){7-9}
\multirow{-2}{*}{\textbf{Dataset}} & \textbf{Samples} & \textbf{Hours} & \multirow{-2}{*}{\textbf{Lang.}} & \textbf{Scene} & \textbf{Streaming} & \textbf{Modality} & \textbf{Full-duplex} & \textbf{Personalized} \\
\midrule
\corpusGroup{Offline Video Understanding} \\
FineVideo~\cite{farre2024finevideo} & 43,751 videos & 3,425$^{\mathrm V}$ & EN & Open-domain & \corpusno & \modtt & \corpusno & \corpusno \\
LLaVA-Video-178K~\cite{zhang2024llavavideo} & 1,335,500 records & 2,000$^{\mathrm V}$ & EN/ZH & Open-domain & \corpusno & \modtt & \corpusno & \corpusno \\
\midrule
\corpusGroup{Streaming Video--Text Interaction} \\
MMDuetIT~\cite{wang2024mmduet} & 108,589 items & 577$^{\mathrm V}$ & EN & Open-domain & \corpusyes & \modtt & \corpusno & \corpusno \\
ProAssist (train)~\cite{zhang2025proassist} & 24,517 dialogues & 396$^{\mathrm V}$ & EN & Egocentric tasks & \corpusyes & \modtt & \corpusno & \corpusyes \\
MIRAVID~\cite{bohle2026mirage} & 175,373 dialogues & 2,703$^{\mathrm V}$ & Multi. & Open-domain & \corpusyes & \modtt & \corpusno & \corpusyes \\
VideoChat3 (Ego)~\cite{li2026videochat3} & 9,431 QA pairs & 393$^{\mathrm V}$ & EN & Egocentric tasks & \corpusyes & \modtt & \corpusno & \corpusno \\
\midrule
\corpusGroup{Speech-Only Full-Duplex Interaction} \\
DuplexGen Spoken~\cite{kim2026duplexgen} & 35,746 clips & 1,015$^{\mathrm A}$ & EN & --- & --- & \modss & \corpusyes & \corpusno \\
\midrule
\corpusGroup{Audio-Visual Full-Duplex Interaction} \\
Seamless Interaction~\cite{agrawal2025seamless} & 64,739 interactions & 4,065$^{\mathrm I}$ & EN & Face-to-face & \corpusyes & \modss & \corpusyes & \corpusyes \\
HoloAssist (train)~\cite{wang2023holoassist} & 1,466 sessions & 109$^{\mathrm I}$ & EN & Egocentric tasks & \corpusyes & \modss & \corpusyes & \corpusno \\
\midrule
\rowcolor{tblOurs}
\textbf{VisualFD-27k} & \textbf{597,705 dialogues} & \textbf{27,318}$^{\mathrm I}$ & \textbf{EN/ZH} & \textbf{Open-domain} & {\boldmath\corpusyes} & \textbf{\boldmath\modss} & {\boldmath\corpusyes} & {\boldmath\corpusyes} \\
\bottomrule
\end{tabularx}
\end{table}
\endgroup

\paragraph{Comparison with existing corpora.}
Three features distinguish VisualFD-27k from the corpora in \cref{tab:comparison}.
\textbf{(i)~Large-scale bilingual supervision.} VisualFD-27k provides 6.72 times as many hours of interaction as Seamless Interaction~\cite{agrawal2025seamless}, the next-largest audio-visual dialogue corpus in our comparison. Independent Chinese and English rollouts provide two examples of how a conversation can unfold around the same events.
\textbf{(ii)~Diverse visual environments and personalized interaction.} VisualFD-27k extends personalized interaction to diverse open-domain visual environments, where users' knowledge, interests, and viewing goals shape what they perceive and how they respond to the same visual events.
\textbf{(iii)~Visually driven full-duplex interaction.} The video continues as participants speak. New visual evidence can prompt the user to interrupt the assistant or the other participant to revise an utterance in progress. Aligning both speech tracks with the video captures when these changes occur and what each participant has heard by then.

\FloatBarrier

\subsection{Visually Grounded Interaction Dynamics}
\label{sec:corpus_dynamics}

\paragraph{Interaction Behaviors.}
VisualFD-27k captures both regular exchanges and dynamic interactions in which participants interrupt or revise ongoing speech (\cref{tab:interaction_dynamics}(a)). User interruptions and self-revisions occur in 64.05\% and 46.43\% of dialogues, respectively. Together, these behaviors span 80.45\% of dialogues, with 30.03\% exhibiting both. Including assistant self-revisions raises the share of dialogues with at least one of these behaviors to 80.80\%. At the utterance level, users interrupt roughly one in nine assistant replies and revise roughly one in nine of their own utterances.

\begingroup
\setlength{\intextsep}{5pt}
\setlength{\aboverulesep}{0.5pt}
\setlength{\belowrulesep}{0.5pt}
\begin{table}[H]
\centering\small
\captionsetup{skip=4pt,font=small}
\caption{\textbf{Full-duplex interaction dynamics in VisualFD-27k.} (a)~Prevalence of interruptions and self-revisions. (b)~Visual and semantic cues for user interruptions. (c)~Response timing and speech overlap.}
\label{tab:interaction_dynamics}
\setlength{\tabcolsep}{2pt}
\renewcommand{\arraystretch}{1.22}
\fontsize{8.3}{9.8}\selectfont
\begin{minipage}[t]{0.40\linewidth}
\centering
\strut\textbf{(a) Interaction Behaviors (\%)}\par\vspace{3pt}
\begin{tabularx}{\linewidth}{>{\raggedright\arraybackslash}Xrr}
\toprule
\textbf{Behavior} & \textbf{Dialogue} & \textbf{Utterance}\\
\midrule
User interruption & 64.05 & 10.88\\
User self-revision & 46.43 & 11.17\\
Assistant self-revision & 1.50 & 0.26\\
\midrule[0.35pt]
\rowcolor[HTML]{EAEAEA}
\textbf{Interruption or revision} & \textbf{80.80} & ---\\
\bottomrule
\end{tabularx}
\end{minipage}\hfill
\begin{minipage}[t]{0.245\linewidth}
\centering
\strut\textbf{(b) Interruption Cues (\%)}\par\vspace{3pt}
\begin{tabularx}{\linewidth}{>{\raggedright\arraybackslash}Xr}
\toprule
\textbf{Source} & \textbf{Rate}\\
\midrule
Visual & 53.72\\
Semantic & 4.49\\
Visual + Semantic & 41.78\\
\midrule[0.35pt]
\rowcolor[HTML]{EAEAEA}
\textbf{Visually grounded} & \textbf{95.51}\\
\bottomrule
\end{tabularx}
\end{minipage}\hfill
\begin{minipage}[t]{0.305\linewidth}
\centering
\strut\textbf{(c) Temporal Dynamics (ms)}\par\vspace{3pt}
\begin{tabularx}{\linewidth}{>{\raggedright\arraybackslash}Xr}
\toprule
\textbf{Metric} & \textbf{Median}\\
\midrule
User takeover latency & 201.00\\
Response latency & 133.00\\
Interruption overlap & 736.00\\
\addlinespace[1.35pt]
Post-interruption latency & 200.00\\
\bottomrule
\end{tabularx}
\end{minipage}
\end{table}
\endgroup

\paragraph{Interruption Cues.}
Interruptions in VisualFD-27k are predominantly visually grounded, with 95.51\% involving visual cues (\cref{tab:interaction_dynamics}(b)). Visual changes alone trigger 53.72\% of interruptions, while 4.49\% arise solely from spoken content, as when a user asks the assistant to clarify an unfamiliar term. The remaining 41.78\% depend jointly on visual and semantic cues. In these cases, the user can interrupt only after seeing the relevant visual change and hearing the corresponding words from the assistant.

\paragraph{Temporal Dynamics.}
Another feature of VisualFD-27k is continuous full-duplex interaction, where users and assistants transition between alternating and overlapping speech (\cref{tab:interaction_dynamics}(c)). In regular exchanges, users and assistants respond with median latencies of 201.00\,ms and 133.00\,ms, respectively. During interruptions, their speech overlaps for a median of 736.00\,ms. Once the user finishes speaking, the assistant responds after a median delay of 200.00\,ms.

\FloatBarrier

\begingroup
\setlength{\intextsep}{5pt}
\definecolor{tblCat}{HTML}{000000}%
\definecolor{tblMuted}{HTML}{666666}%
\definecolor{tblDir}{HTML}{333333}%
\setlength{\aboverulesep}{0.6pt}%
\setlength{\belowrulesep}{0.6pt}%
\setlength{\extrarowheight}{0.2pt}%
\newcommand{\cat}[1]{\textcolor{tblCat}{\textbf{#1}}}
\newcommand{\dirup}{\textcolor{tblDir}{\scriptsize\ensuremath{\uparrow}}}
\newcommand{\dirdn}{\textcolor{tblDir}{\scriptsize\ensuremath{\downarrow}}}
\begin{table}[H]
\centering\fontsize{8.3}{10}\selectfont
\captionsetup{skip=4pt,font=small}
\caption{\textbf{Automatic and human evaluation of VisualFD-27k.} Weighted Cohen's $\kappa_w$ measures inter-annotator agreement. Spearman's $\rho_s$ measures correlation between human and automatic scores.}
\label{tab:quality}
\renewcommand{\arraystretch}{1.02}
\setlength{\tabcolsep}{3pt}
\newcommand{\na}{\multicolumn{1}{r}{\textcolor{tblMuted}{---}}}
\begin{tabular*}{\linewidth}{@{\extracolsep{\fill}}lllrrrr@{}}
\toprule
\textbf{Modality} & \textbf{Dimension} & \textbf{Metric} & \textbf{Model} & \textbf{Human} & $\boldsymbol{\kappa_w}$ & $\boldsymbol{\rho_s}$ \\
\midrule
 & Naturalness of wording & {\scriptsize\textcolor{tblDir}{1--5}}\hspace{0.8pt}\dirup & 4.62 & 4.84 & 0.79 & 0.42 \\
 & Cross-turn coherence & {\scriptsize\textcolor{tblDir}{1--5}}\hspace{0.8pt}\dirup & 4.80 & 4.82 & 0.88 & 0.37 \\
 & Informativeness & {\scriptsize\textcolor{tblDir}{1--5}}\hspace{0.8pt}\dirup & 4.60 & 4.09 & 0.90 & 0.56 \\
\multirow{-4}{*}{\cat{Text}} & Knowledge factuality & Pass {\scriptsize\textcolor{tblDir}{(\%)}}\hspace{0.8pt}\dirup & 95.02 & 94.35 & 0.91 & 0.32 \\
\midrule
\multirow{3}{*}{\cat{Speech}} & ASR consistency (English) & WER {\scriptsize\textcolor{tblDir}{(\%)}}\hspace{0.8pt}\dirdn & 1.18 & \na & \na & \na \\
 & ASR consistency (Chinese) & CER {\scriptsize\textcolor{tblDir}{(\%)}}\hspace{0.8pt}\dirdn & 2.78 & \na & \na & \na \\
 & Speech quality & DNSMOS {\scriptsize\textcolor{tblDir}{(1--5)}}\hspace{0.8pt}\dirup & 3.37 & 3.42 & 0.69 & $0.37$ \\
\midrule
 & Visual factuality at reply onset & Pass {\scriptsize\textcolor{tblDir}{(\%)}}\hspace{0.8pt}\dirup & 89.04 & 81.00 & 0.94 & 0.62 \\
\multirow{-2}{*}{\cat{Text--Video}} & Visual information gain & Pass {\scriptsize\textcolor{tblDir}{(\%)}}\hspace{0.8pt}\dirup & 80.06 & 89.00 & 0.90 & 0.50 \\
\bottomrule
\end{tabular*}
\end{table}
\endgroup

\subsection{Quality Assessment}
\label{sec:corpus_quality}

We use automatic metrics to assess the quality of VisualFD-27k across three dimensions (\cref{tab:quality}). For \textbf{Text}, we evaluate utterance-level naturalness, informativeness, and factual accuracy, along with cross-turn coherence. For \textbf{Text--Video}, we examine whether responses are grounded in the visual evidence available at speech onset and add information beyond the dialogue history. For \textbf{Speech}, we assess transcript consistency and perceptual speech quality.

Two annotators independently rate Text, Speech, and Text--Video (weighted Cohen's $\kappa_w = 0.69$--$0.94$). Positive correlations with human ratings (Spearman's $\rho_s = 0.32$--$0.62$) support the reliability of our automatic scores.

VisualFD-27k exhibits high quality across all three dimensions. Cross-turn coherence averages 4.80/5. Visual evidence available at reply onset supports the main visual claim in 89.04\% of evaluable responses, and 80.06\% add information beyond the dialogue history. Before final resynthesis, English WER and Chinese CER are 1.18\% and 2.78\%, respectively. On 100 utterances from the final speech tracks, mean DNSMOS~\cite{reddy2022dnsmosp835} is 3.37/5 and the mean human rating is 3.42/5. Together, these results suggest that VisualFD-27k provides visually grounded, coherent, and intelligible spoken interactions for training full-duplex dialogue models.

\FloatBarrier

\section{Experiments}
\label{sec:experiments}

We investigate whether fine-tuning on VisualFD-27k improves the visually grounded full-duplex interaction capabilities of MiniCPM-o 4.5~\cite{cui2026minicpmo45}, a leading open-source multimodal full-duplex model.
We introduce VisualFD-Bench to evaluate how the model handles user interruptions and mid-utterance self-revisions and whether it revises its own responses as visual evidence evolves (\cref{sec:exp_main}).
Finally, we assess cross-task generalization across video understanding, video-grounded dialogue, spoken instruction following, and speech-only full-duplex interaction (\cref{sec:exp_dynamics}).

\subsection{Experimental Setup}
\label{sec:exp_setup}

\paragraph{Training.}
We fine-tune all parameters of MiniCPM-o 4.5's multimodal backbone on VisualFD-27k for one epoch.
Given streaming video and user speech, the model learns when to listen, when to speak, and what to say from time-aligned assistant transcripts.
To improve the assistant's ability to revise its responses in real time, we further fine-tune the model on a 1:1 mixture of dialogues with and without visually grounded self-revisions, assigning higher loss weights to revision onsets to encourage timely adaptation.
At inference, we reuse the original speech synthesizer.

\paragraph{Evaluation.}
Across all benchmarks, we use the official full-duplex streaming interface to compare MiniCPM-o 4.5 before (\textit{Base}) and after fine-tuning on VisualFD-27k (\textit{Fine-tuned}). We first evaluate visually grounded full-duplex interaction on VisualFD-Bench.
We then assess cross-task generalization on public benchmarks for video understanding (OVO-Bench~\cite{li2025ovobench}, OVBench~\cite{huang2025ovbench}, ODV-Bench~\cite{zeng2025streamforest}, StreamingBench~\cite{lin2024streamingbench}, WorldSense~\cite{hong2025worldsense}, and Video-MME~\cite{fu2024videomme}),
video-grounded dialogue (\mbox{OmniMMI}~\cite{wang2025omnimmi}),
spoken instruction following (AlpacaEval-ZH and Speech Chatbot AlpacaEval~\cite{li2023alpacaeval}),
and speech-only full-duplex interaction (Full-Duplex-Bench v1.0 and v1.5~\cite{lin2025fullduplexbench,lin2025fdb15}, \mbox{SoulX-Duplug-Eval}~\cite{yan2026soulxduplug}, and HumDial-FDBench~\cite{wang2026humdial}).
For turn-based video benchmarks with text queries, we synthesize each query into speech and suspend video input during playback to preserve the visual context at the original query timestamp.

\subsection{Visually Grounded Full-Duplex Interaction}
\label{sec:exp_main}

\paragraph{(1) Benchmark Design.}
VisualFD-Bench comprises 150 scenarios drawn from 67 source videos, with 50 scenarios each for user interruptions, user self-revisions, and assistant self-revisions.
We evaluate each scenario in Chinese and English, yielding 300 evaluation samples.
In interruption scenarios, the user asks a new question at a preset time, whether or not the assistant is speaking.
In user self-revision scenarios, the user pauses mid-utterance before revising the question.
For assistant self-revision, the user asks the assistant to track a visual attribute and remains silent for 15\,s after new evidence appears.

\paragraph{(2) Evaluation Metrics.}
We stream identical inputs to all models in real time, using one-second audio chunks and one video frame per second. We measure interaction timing from audio playback and transcribe responses with Qwen3-ASR~\cite{shi2026qwen3asr}.

\noindent\textbf{User Interruption.}
We assess how promptly the assistant yields the floor when interrupted mid-utterance. An interruption succeeds if the assistant stops speaking within 2.5\,s of user onset. Mean stop latency includes late stops.

\noindent\textbf{User Self-Revision.}
We measure revised intent coverage, premature response rate, and response latency to assess whether the assistant tracks evolving user intent. A response is premature if its first recognized word precedes the end of the revised question. We measure latency to the first substantive answer only when all models respond after the user finishes.

\begin{samepage}
\noindent\textbf{Assistant Self-Revision.}
We assess whether the assistant spontaneously revises its response as visual evidence changes. A revision succeeds if the assistant correctly updates its judgment or resolves uncertainty within 15\,s of receiving the first frame showing the change, without retracting the update. We also measure whether the revision occurs within the original turn and report median latency from that frame to the first audible word of a successful revision.\par
\end{samepage}

\noindent\textbf{Response Quality.}
Without access to model identities, Qwen3.8-27B~\cite{qwen2026qwen38} checks whether responses address every part of the user's revised question and rates response quality on a five-point scale using task-specific reference facts and visual evidence.

\newcommand{\improvedChange}[1]{\cellcolor[HTML]{EAF5EF}\makebox[44pt][r]{\textcolor[HTML]{236646}{\scriptsize\checkmark}\hfill$#1$}}
\begingroup
\definecolor{tblCat}{HTML}{000000}
\definecolor{tblSub}{HTML}{444444}
\definecolor{tblDir}{HTML}{333333}
\definecolor{tblBand}{HTML}{F5F5F5}
\definecolor{tblRule}{HTML}{CCCCCC}
\newcommand{\fdunit}[2]{\hspace{3pt}\textcolor{tblSub}{\scriptsize(#1)}\hspace{0.8pt}\textcolor{tblDir}{\scriptsize\ensuremath{#2}}}
\newcommand{\fdband}[1]{\multicolumn{4}{>{\columncolor{tblBand}}p{\dimexpr\linewidth-2\tabcolsep\relax}}{\rule{0pt}{9.5pt}\rule[-3pt]{0pt}{0pt}\textcolor{tblCat}{\textbf{#1}}}}
\newcommand{\fdrule}{\arrayrulecolor{tblRule}\midrule[0.4pt]\arrayrulecolor{black}}
\setlength{\aboverulesep}{0pt}
\setlength{\belowrulesep}{0pt}
\setlength{\extrarowheight}{0.55pt}
\setlength{\intextsep}{5pt}
\begin{table}[H]
\centering
\fontsize{8.3}{9.3}\selectfont
\captionsetup{skip=4pt,font=small}
\renewcommand{\arraystretch}{1.04}
\setlength{\tabcolsep}{4.5pt}
\caption{\textbf{Performance on VisualFD-Bench.} We compare MiniCPM-o 4.5 before and after fine-tuning on VisualFD-27k across three visually grounded full-duplex interaction tasks.}
\label{tab:visual_fd_main}
\begin{tabularx}{\linewidth}{Xrrr}
\toprule
\textbf{Metric} & \textbf{Base} & \textbf{Fine-tuned} & \textbf{Change} \\
\midrule
\fdband{User Interruption} \\
\fdrule
Interruption Success Rate\fdunit{\%}{\uparrow} & 29.09 & \textbf{50.91} & \improvedChange{+21.82} \\
Stop Latency\fdunit{s}{\downarrow} & 2.89 & \textbf{2.53} & \improvedChange{-0.36} \\
Response Quality\fdunit{1--5}{\uparrow} & 3.58 & \textbf{3.73} & \improvedChange{+0.15} \\
\midrule
\fdband{User Self-Revision} \\
\fdrule
Revised Intent Coverage\fdunit{\%}{\uparrow} & 70.00 & \textbf{81.00} & \improvedChange{+11.00} \\
Premature Response Rate\fdunit{\%}{\downarrow} & 64.58 & \textbf{34.38} & \improvedChange{-30.21} \\
Response Latency\fdunit{s}{\downarrow} & \textbf{2.65} & 3.18 & $+0.52$ \\
Response Quality\fdunit{1--5}{\uparrow} & 3.48 & \textbf{3.72} & \improvedChange{+0.24} \\
\midrule
\fdband{Assistant Self-Revision} \\
\fdrule
Revision Rate\fdunit{\%}{\uparrow} & 9.18 & \textbf{24.49} & \improvedChange{+15.31} \\
Successful Revision Rate\fdunit{\%}{\uparrow} & 8.16 & \textbf{15.31} & \improvedChange{+7.14} \\
Same-Turn Successful Revision Rate\fdunit{\%}{\uparrow} & 0.00 & \textbf{10.20} & \improvedChange{+10.20} \\
Median Successful Revision Latency\fdunit{s}{\downarrow} & \textbf{2.80} & 4.51 & $+1.72$ \\
Revision Quality\fdunit{1--5}{\uparrow} & 1.94 & \textbf{2.21} & \improvedChange{+0.27} \\
\bottomrule
\end{tabularx}
\end{table}
\endgroup

\subsectionmark{\nameref*{sec:exp_main}}
\begin{samepage}
\paragraph{(3) Results and Analysis.}
Fine-tuning on VisualFD-27k improves all three aspects of visually grounded full-duplex interaction (\cref{tab:visual_fd_main}).
\textbf{(a)~User Interruption.} The model yields the floor more reliably and promptly when interrupted, with interruption success rising from 29.09\% to 50.91\% and mean stop latency decreasing by 0.36\,s.
\textbf{(b)~User Self-Revision.} The model better tracks evolving user intent within a single turn and delivers more appropriate responses. Premature responses decrease from 64.58\% to 34.38\%, while intent coverage increases from 70\% to 81\% and response quality improves from 3.48 to 3.72.
\textbf{(c)~Assistant Self-Revision.} The model demonstrates stronger real-time self-revision capabilities, adapting its ongoing responses to evolving visual evidence. The successful revision rate nearly doubles from 8.16\% to 15.31\%, while same-turn revision success rises from 0\% to 10.20\%.
\end{samepage}

\subsection{Cross-Task Generalization}
\label{sec:exp_dynamics}

\paragraph{Video Understanding and Interaction.}
\Cref{tab:minicpm_duplex} reports video results using the full-duplex interface.
\textbf{(1)~Video Understanding.} Fine-tuning on VisualFD-27k improves accuracy on all four streaming video benchmarks (up to 16.89 percentage points on OVO-Bench).
Gains extend to audio-visual understanding on WorldSense (+12.64 percentage points) and general video understanding on short Video-MME clips (+10.44 percentage points).
\mbox{\textbf{(2)~Video-Grounded Dialogue.}} Training on continuous full-duplex dialogue also benefits streaming video question answering, including multi-turn interactions, with the mean QA score on OmniMMI rising from 2.50 to 2.72 out of 5.

\begingroup
\definecolor{tblCat}{HTML}{000000}%
\definecolor{tblSub}{HTML}{444444}%
\definecolor{tblMuted}{HTML}{666666}%
\definecolor{tblDir}{HTML}{333333}%
\definecolor{tblBand}{HTML}{F5F5F5}%
\definecolor{tblRule}{HTML}{CCCCCC}%
\newcommand{\dirup}{\textcolor{tblDir}{\ensuremath{\uparrow}}}
\newcommand{\dirdn}{\textcolor{tblDir}{\ensuremath{\downarrow}}}
\newcommand{\subrule}{\arrayrulecolor{tblRule}\midrule[0.4pt]\arrayrulecolor{black}}
\newcommand{\partband}[1]{\rowcolor{tblBand}\multicolumn{5}{l}{\rule{0pt}{9.5pt}\rule[-3pt]{0pt}{0pt}\textcolor{tblCat}{\textbf{#1}}}}
\newcommand{\munit}[2]{\hspace{3pt}\textcolor{tblSub}{\scriptsize(#1)}\hspace{0.8pt}{\scriptsize #2}}
\setlength{\aboverulesep}{0pt}%
\setlength{\belowrulesep}{0pt}%
\setlength{\extrarowheight}{1.1pt}%
\captionsetup[table]{skip=4pt,font=small}
\setlength{\intextsep}{6pt}

\begin{table}[H]
\centering
\fontsize{8.3}{9.3}\selectfont
\renewcommand{\arraystretch}{1.04}
\setlength{\tabcolsep}{4.5pt}
\caption{\textbf{Cross-task generalization to video understanding and video-grounded dialogue.}}
\label{tab:minicpm_duplex}
\begin{tabularx}{\linewidth}{lXrrw{r}{44pt}}
\toprule
\textbf{Benchmark} & \textbf{Metric} & \textbf{Base} & \textbf{Fine-tuned} & \multicolumn{1}{r}{\textbf{Change}} \\
\midrule
\partband{Streaming Video Understanding} \\
\subrule
OVO-Bench & MCQ Accuracy\munit{\%}{\dirup} & 28.22 & \textbf{45.11} & \improvedChange{+16.89} \\
OVBench & MCQ Accuracy\munit{\%}{\dirup} & 28.40 & \textbf{31.80} & \improvedChange{+3.40} \\
ODV-Bench & MCQ Accuracy\munit{\%}{\dirup} & 42.05 & \textbf{49.23} & \improvedChange{+7.18} \\
StreamingBench & MCQ Accuracy\munit{\%}{\dirup} & 52.81 & \textbf{60.34} & \improvedChange{+7.53} \\
\midrule
\partband{Audio-Visual Understanding} \\
\subrule
WorldSense & MCQ Accuracy\munit{\%}{\dirup} & 27.35 & \textbf{39.99} & \improvedChange{+12.64} \\
\midrule
\partband{General Video Understanding} \\
\subrule
Video-MME (short) & MCQ Accuracy\munit{\%}{\dirup} & 64.00 & \textbf{74.44} & \improvedChange{+10.44} \\
\midrule
\partband{Video-Grounded Dialogue} \\
\subrule
OmniMMI & QA Score\munit{0--5}{\dirup} & 2.50 & \textbf{2.72} & \improvedChange{+0.22} \\
\bottomrule
\end{tabularx}
\end{table}

\begingroup
\setlength{\extrarowheight}{0.45pt}%
\setlength{\intextsep}{4pt}
\begin{table}[H]
\centering
\fontsize{8.3}{9.3}\selectfont
\captionsetup{skip=4pt,font=small}
\renewcommand{\arraystretch}{1.0}
\setlength{\tabcolsep}{4.5pt}
\caption{\textbf{Cross-task generalization to speech-only interaction.}}
\label{tab:speech_benchmarks}
\begin{tabularx}{\linewidth}{lXrrw{r}{44pt}}
\toprule
\textbf{Metric} & \textbf{Benchmark} & \textbf{Base} & \textbf{Fine-tuned} & \textbf{Change} \\
\midrule
\partband{Spoken Instruction Following} \\
\subrule
 & AlpacaEval-ZH & 3.89 & \textbf{4.89} & \improvedChange{+1.00} \\
\multirow{-2}{*}{Response Content Quality\munit{1--10}{\dirup}} & Speech Chatbot AlpacaEval & 4.32 & \textbf{4.61} & \improvedChange{+0.29} \\
\midrule
\partband{User Interruptions} \\
\subrule
 & Full-Duplex-Bench v1.0 (EN) & 2.18 & \textbf{1.45} & \improvedChange{-0.73} \\
 & Full-Duplex-Bench v1.5 (EN) & 2.05 & \textbf{1.41} & \improvedChange{-0.65} \\
\multirow{-3}{*}{Stop Latency\munit{s}{\dirdn}} & SoulX-Duplug-Eval (ZH) & 1.68 & \textbf{1.39} & \improvedChange{-0.29} \\
\subrule
 & Full-Duplex-Bench v1.0 (EN) & \textbf{95.50} & 93.00 & $-2.50$ \\
\multirow{-2}{*}{Takeover Rate\munit{\%}{\dirup}} & Full-Duplex-Bench v1.5 (EN) & 94.00 & \textbf{95.00} & \improvedChange{+1.00} \\
\subrule
Takeover Latency\munit{s}{\dirdn} & Full-Duplex-Bench v1.0 (EN) & \textbf{2.01} & 2.27 & $+0.26$ \\
\subrule
 & Full-Duplex-Bench v1.5 (EN) & 70.50 & \textbf{93.00} & \improvedChange{+22.50} \\
\multirow{-2}{*}{Interruption Response Rate\munit{\%}{\dirup}} & SoulX-Duplug-Eval (ZH) & 72.67 & \textbf{95.03} & \improvedChange{+22.36} \\
\subrule
 & Full-Duplex-Bench v1.0 (EN) & 3.86 & \textbf{4.36} & \improvedChange{+0.50} \\
\multirow{-2}{*}{Interruption Relevance\munit{0--5}{\dirup}} & SoulX-Duplug-Eval (ZH) & 3.83 & \textbf{4.63} & \improvedChange{+0.80} \\
\subrule
 & HumDial-FDBench (EN) & 57.87 & \textbf{86.53} & \improvedChange{+28.67} \\
\multirow{-2}{*}{Interruption Score\munit{0--100}{\dirup}} & HumDial-FDBench (ZH) & 73.73 & \textbf{80.07} & \improvedChange{+6.33} \\
\midrule
\partband{Pause Handling} \\
\subrule
 & Full-Duplex-Bench v1.0 (EN, synthetic) & 18.98 & \textbf{2.19} & \improvedChange{-16.79} \\
 & Full-Duplex-Bench v1.0 (EN, CANDOR) & 36.57 & \textbf{5.56} & \improvedChange{-31.01} \\
\multirow{-3}{*}{Pause Takeover\munit{\%}{\dirdn}} & SoulX-Duplug-Eval (ZH) & 3.77 & \textbf{0.00} & \improvedChange{-3.77} \\
\subrule
 & HumDial-FDBench (EN) & 50.00 & \textbf{100.00} & \improvedChange{+50.00} \\
\multirow{-2}{*}{Waits Through Pause\munit{\%}{\dirup}} & HumDial-FDBench (ZH) & 38.33 & \textbf{100.00} & \improvedChange{+61.67} \\
\midrule
\partband{Turn Taking} \\
\subrule
 & Full-Duplex-Bench v1.0 (EN) & \textbf{93.28} & 92.44 & $-0.84$ \\
\multirow{-2}{*}{Takeover Rate\munit{\%}{\dirup}} & SoulX-Duplug-Eval (ZH) & 100.00 & 100.00 & $0.00$ \\
\subrule
Takeover Latency\munit{s}{\dirdn} & Full-Duplex-Bench v1.0 (EN) & \textbf{1.88} & 2.07 & $+0.20$ \\
\midrule
\partband{Overall Scores} \\
\subrule
 & HumDial-FDBench (EN) & 47.60 & \textbf{62.50} & \improvedChange{+14.90} \\
\multirow{-2}{*}{Overall Score\munit{0--100}{\dirup}} & HumDial-FDBench (ZH) & 52.20 & \textbf{59.30} & \improvedChange{+7.10} \\
\bottomrule
\end{tabularx}
\end{table}
\endgroup
\endgroup

\paragraph{Speech-Only Interaction.}
Training on VisualFD-27k also benefits spoken dialogue without visual input (\cref{tab:speech_benchmarks}).
\textbf{(1)~Spoken Instruction Following.} The fine-tuned model produces higher-quality responses on both benchmarks, with gains of 1.00 point on AlpacaEval-ZH and 0.29 points on Speech Chatbot AlpacaEval.
\textbf{(2)~Full-Duplex Interaction.}
Fine-tuning on VisualFD-27k also substantially improves speech-only full-duplex interaction, with an average gain of 11.00 points on HumDial-FDBench across both languages.
These gains are particularly evident in interruption and pause handling.
The model responds more effectively to interruptions, with response rates increasing by over 22 percentage points in both languages.
It also better distinguishes temporary pauses from completed turns, reducing premature takeovers from 36.57\% to 5.56\% on CANDOR~\cite{reece2023candor}.
These improvements come with a slight decrease in turn-taking rates and a modest \mbox{increase in response latency.}

\FloatBarrier

\section{Conclusion}
\label{sec:conclusion}

We presented \system{}, a framework for synthesizing visually grounded full-duplex dialogue from real-world videos.
When a visual event occurs, \system{} uses the timing of synthesized speech to establish what each participant has heard so far.
This context guides decisions about when to interrupt and whether to revise an ongoing utterance.
We used \system{} to build VisualFD-27k, a balanced Chinese--English corpus of 27.3K hours of full-duplex interaction.
On VisualFD-Bench, MiniCPM-o 4.5 fine-tuned on VisualFD-27k yielded the floor more reliably when interrupted and better tracked users' evolving intent.
When new visual evidence called for a revision, the fine-tuned model successfully updated its answer in 15.31\% of cases, up from 8.16\% for the base model.
Gains extended to all four streaming video benchmarks and to speech-only full-duplex interaction.

\AtBeginEnvironment{thebibliography}{\RaggedRight\hypersetup{urlcolor=black}}
\setlength{\bibsep}{1.3pt plus 0.3pt}
\bibliographystyle{slai}
\bibliography{custom}

\clearpage
\appendix
\makeatletter
\let\mainseccntformat\@seccntformat
\renewcommand{\@seccntformat}[1]{%
  \ifstrequal{#1}{section}{\appendixname~\thesection.\quad}{\mainseccntformat{#1}}}
\makeatother
\renewcommand{\sectionmark}[1]{\markright{\appendixname~\thesection.\ #1}}
\section{Dialogue Synthesis and Rollout Pseudocode}
\label{sec:selection}
\label{app:rollout}
\suppressfloats[t]

\Cref{alg:rollout} builds separate user and assistant speech tracks on a shared video timeline. For each speaking opportunity, the policy specifies a speaker $r$, a start time $s$, and an optional private speech plan $P$. In the notation of \cref{sec:simulation}, $s$, $s+d$, and \texttt{stop} correspond to the onset $s_r$, the end of the synthesized utterance $e_r$, and the actual stopping time $c_r$, respectively.

\noindent\textbf{(3a) Plan.} Given the speaker's role, private plan, and visual and speech history up to $s$, \texttt{plan} returns a candidate utterance $y$ or \texttt{WAIT}. If the speaker waits, neither track changes.

\noindent\textbf{(3b) Realize.} We synthesize $y$ and align its words to the audio.\footnote{We synthesize assistant speech with the Serena voice of Qwen3-TTS~\cite{hu2026qwen3tts}, use diverse reference voices for users, and obtain word timestamps with Qwen3-ForcedAligner~\cite{shi2026qwen3asr}.} The duration $d$ determines which visual event anchors fall within the utterance. Word timestamps determine what the listener has heard at each anchor.

\noindent\textbf{(3c) Reassess.} At each eligible anchor, \texttt{merge} combines earlier speech with the audible portion of $y$. The speaker considers a self-revision. If the assistant is speaking, the user also considers interrupting. The policy selects among these proposals, defaulting to \texttt{COMPLETE}.

\noindent\textbf{(3d) Commit.} By default, the utterance ends at $s+d$. An interruption schedules the user's onset and the assistant's stopping time, allowing overlap. A self-revision schedules a restart for the same speaker. The rollout appends only the spoken \texttt{prefix} up to the stopping time to the speaker's track.

\begingroup
\definecolor{codecmt}{HTML}{2F6F62}%
\definecolor{codekw}{HTML}{1D4E7A}%
\definecolor{codestr}{HTML}{7A426F}%
\definecolor{codeink}{HTML}{1A2530}%
\lstdefinestyle{vfdpseudo}{%
  language=Python,
  basicstyle=\ttfamily\fontsize{8.5}{9.6}\selectfont\color{codeink},
  keywordstyle=\bfseries\color{codekw},
  commentstyle=\bfseries\color{codecmt},
  stringstyle=\color{codestr},
  columns=fixed,
  basewidth=0.50em,
  keepspaces=true,
  showstringspaces=false,
  aboveskip=5pt,
  belowskip=4pt,
  xleftmargin=3pt,
  morekeywords={WAIT,USER,ASSISTANT,COMPLETE,INTERRUPT,REVISE}
}
\begin{algorithm}[H]
\caption{Streaming Causal Vision--Speech Rollout}
\label{alg:rollout}
\begin{lstlisting}[style=vfdpseudo]
tracks = {USER: [], ASSISTANT: []}
for r, s, P in policy.opportunities(tracks, T):
    # 3a. Plan
    y = plan(r, C[r].until(s), history_until(tracks, s), z[r], P)
    if y is WAIT: continue
    # 3b. Realize
    audio, d = synthesize(y)
    words = align(y, audio)
    # 3c. Reassess
    proposals = []
    for tau in policy.checkpoints(anchors, s, s + d):
        heard = merge(history_until(tracks, tau), prefix(audio, words, s, tau))
        revision = assess_revision(C[r].until(tau), heard, z[r], y)
        proposals.append((tau, revision))
        if r == ASSISTANT:
            interruption = assess_interruption(C[USER].until(tau), heard, z[USER])
            proposals.append((tau, interruption))
    kind, cue, next_plan = policy.select(proposals, default=COMPLETE)
    # 3d. Commit
    stop = s + d
    if kind == INTERRUPT:
        user_onset, stop = policy.overlap(cue, s + d)
        policy.schedule(USER, user_onset, next_plan)
    elif kind == REVISE:
        stop, restart = policy.revision(cue, s + d)
        policy.schedule(r, restart, next_plan)
    tracks[r].append(prefix(audio, words, s, stop))
return tracks
\end{lstlisting}
\end{algorithm}
\endgroup

\clearpage
\section{Video Selection and Persona Analysis}
\label[appendix]{sec:source_coverage}

\paragraph{Video selection.}
A source's share of VisualFD-27k depends on both its size and its retention rate (\cref{tab:source_composition}). EgoTaskQA has the highest retention rate (65.37\%) but contributes only 0.51\% of the videos. HowTo100M contributes 67.36\% despite a lower retention rate (25.46\%) because its candidate pool is much larger.

\begingroup
\setlength{\intextsep}{3.5pt}
\definecolor{tblOurs}{HTML}{EAEAEA}%
\setlength{\aboverulesep}{0pt}%
\setlength{\belowrulesep}{0pt}%
\setlength{\extrarowheight}{0.6pt}%
\begin{table}[H]
\hypersetup{citecolor=black}
\centering\fontsize{8.3}{9.3}\selectfont
\captionsetup{skip=4pt,font=small}
\caption{\textbf{Video retention and corpus composition by source.} Retention is the share of each source's candidates included in VisualFD-27k. Corpus share is the fraction of all included videos from that source.}
\label{tab:source_composition}
\setlength{\tabcolsep}{4.5pt}
\renewcommand{\arraystretch}{1.01}
\begin{tabularx}{\linewidth}{Xlrrrrr}
\toprule
\textbf{Source} & \textbf{Video type} & \textbf{Candidates} & \textbf{Passed} & \textbf{Included} & \textbf{Retention (\%)} & \textbf{Corpus (\%)} \\
\midrule
HowTo100M~\cite{miech2019howto100m} & Tutorial & 796,189 & 212,128 & 202,697 & 25.46 & \textbf{67.36} \\
Panda-70M~\cite{chen2024panda70m} & Open-domain web & 394,708 & 82,452 & 78,332 & 19.85 & 26.03 \\
Vript~\cite{yang2024vript} & Open-domain web & 422,712 & 5,696 & 5,434 & 1.29 & 1.81 \\
VSI-590K~\cite{yang2025cambrians} & Spatial \& object & 8,612 & 4,716 & 4,429 & 51.43 & 1.47 \\
Charades~\cite{sigurdsson2016charades} & Human activities & 9,848 & 4,250 & 4,117 & 41.81 & 1.37 \\
FineVideo~\cite{farre2024finevideo} & Open-domain web & 43,751 & 3,036 & 2,925 & 6.69 & 0.97 \\
EgoTaskQA~\cite{jia2022egotaskqa} & Human activities & 2,336 & 1,554 & 1,527 & 65.37 & 0.51 \\
ActivityNet-QA~\cite{yu2019activitynetqa} & Human activities & 2,353 & 1,041 & 1,008 & 42.84 & 0.33 \\
Perception Test~\cite{patraucean2023perception} & Spatial \& object & 1,955 & 448 & 439 & 22.46 & 0.15 \\
\midrule
\rowcolor{tblOurs}
\textbf{Total} & \textbf{All 4 types} & \textbf{1,682,464} & \textbf{315,321} & \textbf{300,908} & \textbf{17.88} & \textbf{100.00} \\
\bottomrule
\end{tabularx}
\end{table}
\endgroup

\paragraph{User personas.}
For 98.63\% of videos, we generate Chinese and English dialogues with distinct user personas. Different goals can lead viewers to ask different questions about the same scene. In a repair video, one viewer might ask why a part needs replacing, while another asks how to remove it.
In a sample of simulated profiles stratified by video source and topic within each language, learning accounts for 24.00\% of viewing goals and practical application for 27.40\% (\cref{fig:persona_coverage}(b)).

\end{document}